\documentclass[letterpaper, 10 pt, conference]{ieeeconf}  

\IEEEoverridecommandlockouts                              

\IEEEoverridecommandlockouts
\usepackage{hyperref}
\usepackage{graphics} 
\usepackage{epsfig} 
\usepackage{subcaption}
\usepackage{calc}

\title{\LARGE \bf
Flat Tube Bending Actuator for Shape-Changing Wearable Technology
}

\author{Kawinna Nipatphonsakun$^{1}$, Ikumi Hayashi$^{2}$ and Tetsuyou Watanabe$^{1}$%
\thanks{$^{1}$The authors are with the Faculty of Frontier Engineering,
Institute of Science and Engineering, Kanazawa University,
Kanazawa, Ishikawa, 920-1192, Japan.
{\tt\small kawinna-nipat@se.kanazawa-u.ac.jp}}%
\thanks{$^{2}$The author is with the Graduate School of Natural
Science and Technology, Kanazawa University,
Kanazawa, Ishikawa, 920-1192, Japan.}%
\thanks{\copyright~2025 IEEE. Personal use of this material is permitted.
Permission from IEEE must be obtained for all other uses, in any
current or future media, including reprinting/republishing this
material for advertising or promotional purposes, creating new
collective works, for resale or redistribution to servers or lists,
or reuse of any copyrighted component of this work in other works.
DOI: 10.1109/RO-MAN63969.2025.11217668.}%
}

\begin{document}

\maketitle
\thispagestyle{empty}
\pagestyle{empty}

\begin{abstract}

Shape-changing garments have gained increasing attention in wearable technology due to their potential applications in adaptive wearables, assistive technology, and soft robotics. This paper presents the design, fabrication, and experimental evaluation of a flat tube bending actuator, focusing on air pressure, flat tube design, and resulting deformation. The study investigates the relationship between applied pressure and bending angles, the curvature per length, and air leakage for each design. Additionally, the actuators were integrated into a shape-changing garment with optimized flat tube designs. Various air-supplying methods were analyzed to optimize the supplying pressure to resist the leakage of the fabric. Experimental results demonstrate controllable shape transformations by each type of actuator, highlighting the actuator's adaptability for wearable applications.

\end{abstract}

\section{INTRODUCTION}

Soft robotics has gained significant attention recently due to its ability to create compliant, adaptive, and human-friendly systems \cite{Jung}\cite{Choe}. Unlike traditional rigid actuators, soft robotic actuators leverage deformable materials and pneumatic control to achieve smooth and flexible motion. These actuators have been widely explored in wearable technology, particularly in assistive devices \cite{Nguyen}\cite{Zannat}\cite{Elmoughni}, rehabilitation systems \cite{Pan}, and shape-changing textiles \cite{Phan}\cite{Buckner}. One of the most promising soft actuators is the flat tube bending actuator, which inflates to produce controlled bending motion \cite{Tsukagoshi}\cite{Tanaka}. Due to their lightweight nature, ease of fabrication, and tunable deformation, these actuators are well-suited for dynamic shape adaptation in garments. 

Shape-changing wearable technology is at the forefront of adaptive clothing, addressing the growing demand for garments that respond to the wearer's needs \cite{Park}. These garments have applications across various industries, including healthcare, sports, and rehabilitation, offering both performance enhancement and assistive functions \cite{Sanchez}. One of the most promising applications of flat tube actuators is in assistive dressing technologies, which aim to reduce the physical effort and time required for dressing, particularly for individuals with physical disabilities, limited mobility, or age-related impairments \cite{Sato}\cite{Rana}\cite{Kim}. By integrating flat tube bending actuators into garments, clothing can actively adjust its shape to provide a better fit, facilitate dressing, and offer a high degree of customization based on the user's movements and preferences. Previous research has explored the use of soft actuators for autonomous dressing and undressing \cite{Helps}\cite{Hayashi}. In a previous study by Hayashi et al., the flat tube actuator unit featured increased stiffness during bending, which enabled it to widen the armhole region and maintain its shape. However, the structure was not optimized, requiring a moderate air pressure of 40 kPa. Furthermore, the actuator was applied only to a part of the sleeve and did not realize a wearable system that could fully support the dressing and undressing process.

In this study, we optimized the internal flow path to develop flat tube bending actuators made of textile materials that operate at 12 kPa, and we integrated it into a wearable system capable of supporting actual dressing tasks. We analyzed the bending behavior, curvature distribution, and air pressure response of various actuator designs to determine optimal configurations for wearability. The actuators were then applied to the garment, with a key focus on strategic placement, such as at the waist, armholes, and sleeves, while maintaining the flexibility of the fabric to facilitate assistive dressing and user comfort. The purposes of this study are (1) to inflate the garment with air and maintain its shape at lower air pressure and (2) to reduce friction between the garment and the skin by allowing a moderate airflow. These functions enable the body to move smoothly within the garment. Additionally, we explored different air supply mechanisms and leakage rates to ensure optimal performance. By bridging the gap between soft robotics, adaptive wearables, and assistive technology, this research aims to develop intelligent garments that support users with limited mobility, enhancing their independence and quality of life.

\begin{figure}[thpb]
    \centering
       \includegraphics[width=0.48\textwidth]{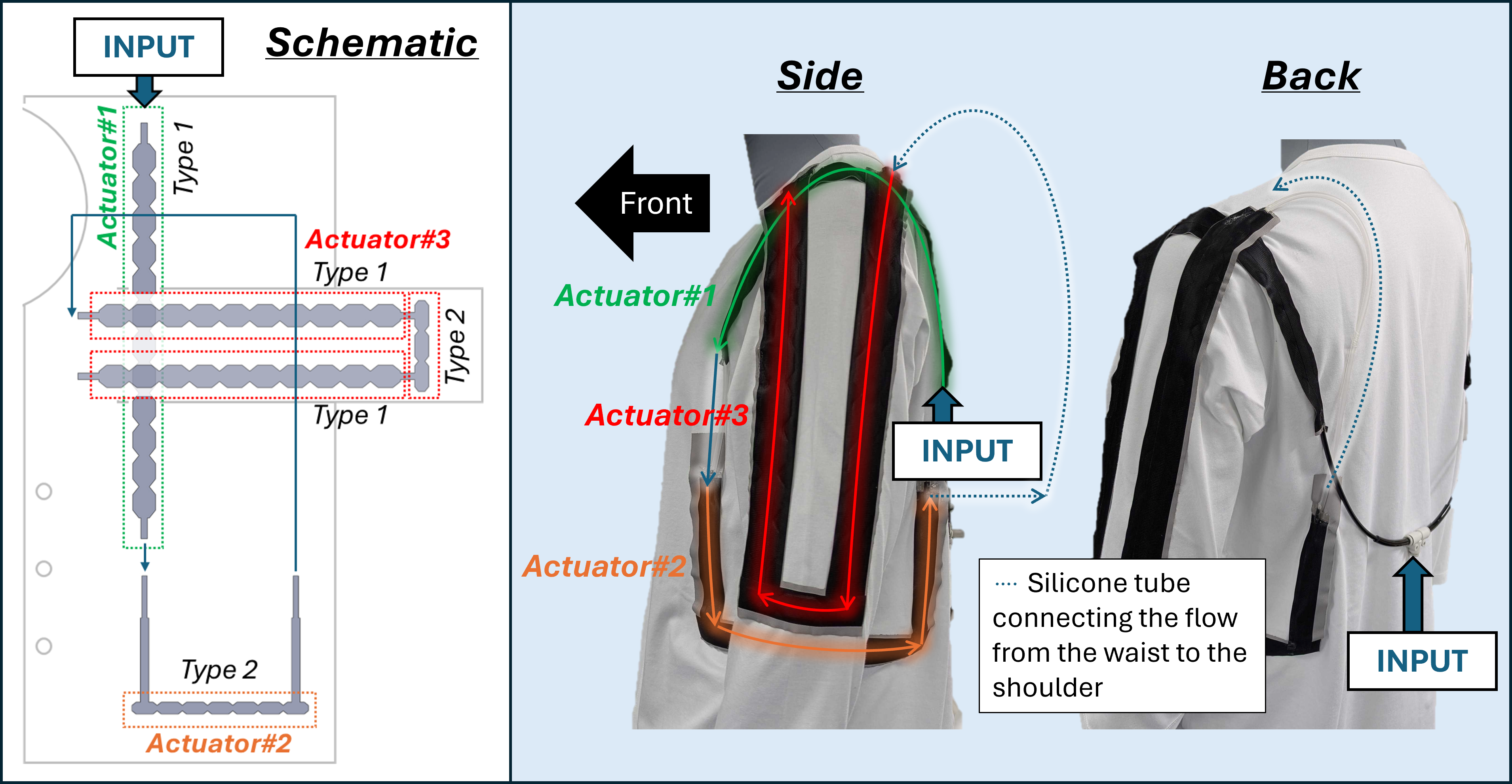}
    \caption{The integration of flat tube actuators into a shape-changing garment (Left) The airflow schematic with optimized flat tube designs. (Right) The shape-changing garment with flat tube actuators. The input air intake went in from the back, behind the shoulder, traveled through the waist, and then went up toward the sleeve.}
    \label{garmax}
 \end{figure}

\section{FLAT TUBE BENDING ACTUATOR DESIGN}

\subsection{Structure and Materials}

Flat tube actuators are soft pneumatic actuators with sealed, compliant chambers that deform when pressurized. The specialty of our actuators is that they are totally made of fabric. The materials used for fabrication include our special fabric (TORAY, Model FX9354-DX) and a 20-mm width thermoplastic polyurethane (TPU) cloth heat-sealing tape to ensure durability and flexibility in the form of textile materials. The structure of the actuator consisted of two layers of the special fabric and a layer of heat-sealing tape (see Fig.\ref{fab}). The design of the actuator's shape includes pre-defined bending zones around the notch-shaped area that enhance directional movement upon inflation toward the softer side due to the strain limitation of the heat-sealing tape, preventing the expansion on the harder side. The bending mechanism is based on the principle that inflation causes the distance between notches to shorten, resulting in curvature. A distinguishing feature of our actuator is that it bends in the opposite direction compared to the soft actuator described in the following paper \cite{Rus}. This characteristic can be beneficial in scenarios where the space on the outer side is limited, allowing the actuator to deform inward without requiring external clearance. In this paper, we explored variations in flat tube designs to optimize bending efficiency.

\subsection{Fabrication Techniques}

The fabrication method is shown in Fig.\ref{faba}. Two layers of special fabric have a bottom layer as a base layer and a middle layer to provide air pockets with a desired shape. These fabrics were shaped using a laser-cutting machine (HAJIME, Model CL1 PLUS) with the imported .ai files converted from .dxf files using Adobe Illustrator 2025. The contour lines in the .dxf files were drawn using SOLIDWORKS 2018. The fabric layers were bonded with heat-sealing tape applied to the top layer and sealed off with the heat using a household electric clothes iron (YAMAZEN, Model ZAE-100) to create airtight chambers.

\subsection{Working Principle}

\begin{figure}[thpb]
   \centering
   \begin{subfigure}[b]{0.2\textwidth}
      \includegraphics[width=1\textwidth]{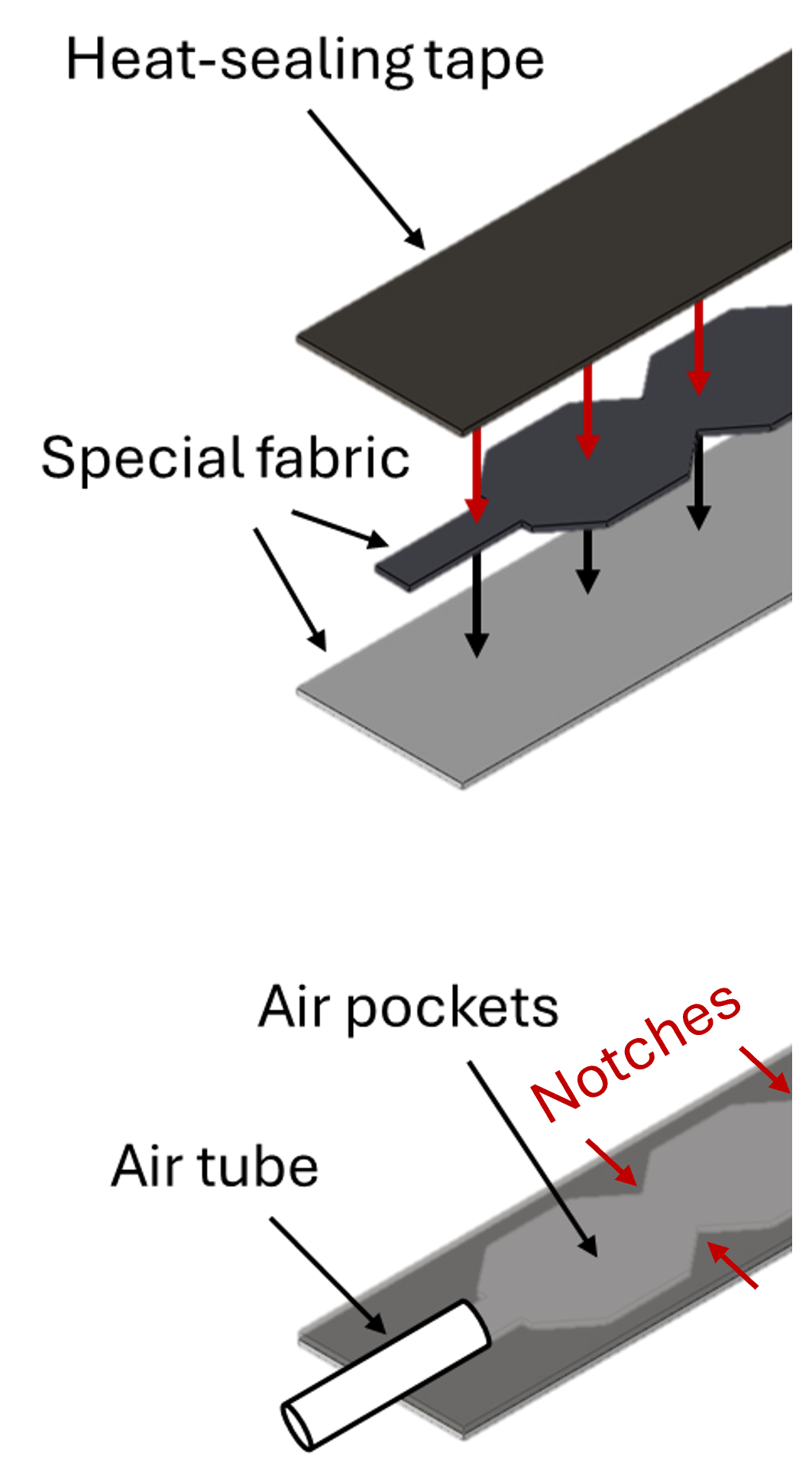}
      \caption{}
      \label{faba}
   \end{subfigure}\hfill
   \begin{subfigure}[b]{0.25\textwidth}
      \includegraphics[width=1\textwidth]{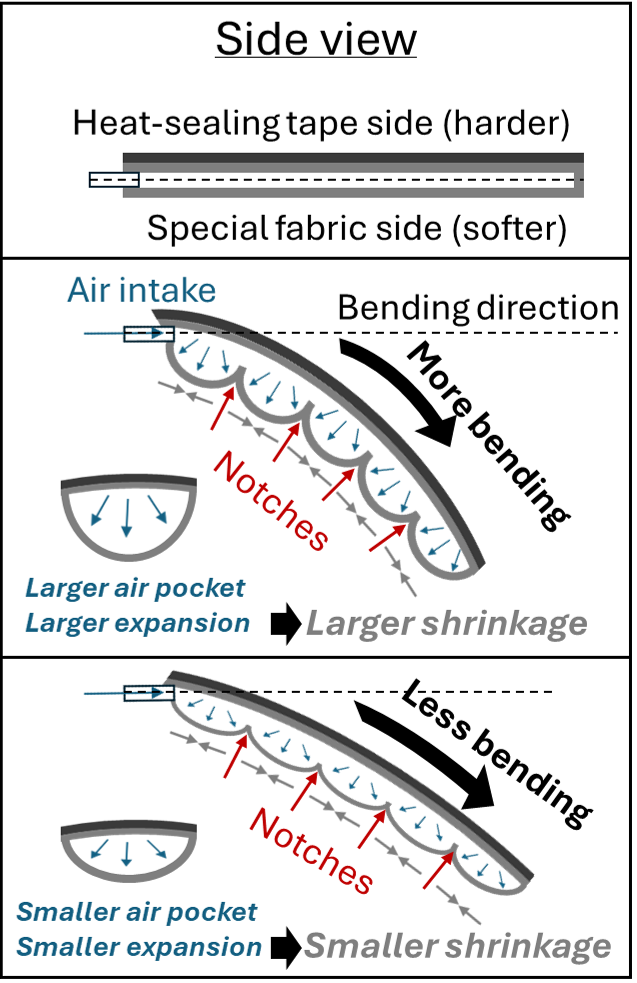}
      \caption{}
      \label{fabc}
   \end{subfigure}
   \caption{The structure and fabrication of the flat tube actuator. (a) Three-layer construction with fabric and heat-sealing tape. (b) A chamber of air pockets was formed with an opening connected to an air tube. The inflated actuator was bent toward the softer side as the fabric stretched outward and shrank in length, with fixed notches guiding the deformation.}
   \label{fab}
   
\end{figure}

The actuator functioned through controlled pneumatic inflation. In contrast to the typical soft actuators, which bend away from the expansion side, our actuators bend toward the expansion of the fabric, as shown in Fig.\ref{fabc}. When air pressure was introduced, the internal volume increased, expanding in size, stretching the fabric and causing it to bend toward the softer and stretchable side without the strain limitation from the heat-sealing tape. The bending on the fabric side occurred as each notch limited the fabric expansion while the pressure in each pocket pushed and stretched the fabric outward, thus resulting in a shrinkage of the length in each partition. The extent of bending depends on the applied pressure, shape of air pockets, and internal air capacity. By modulating these factors, we could achieve precise control over shape transformation. For example, by changing the width or the length of the air pockets, we can change the air capacity of the pockets, reduce the length from the fabric stretch, and change the bending behavior of the actuators, depending on the input air pressure, making them suitable for optimization.

\begin{figure*}[thpb]
   \centering
   \includegraphics[width=1\textwidth]{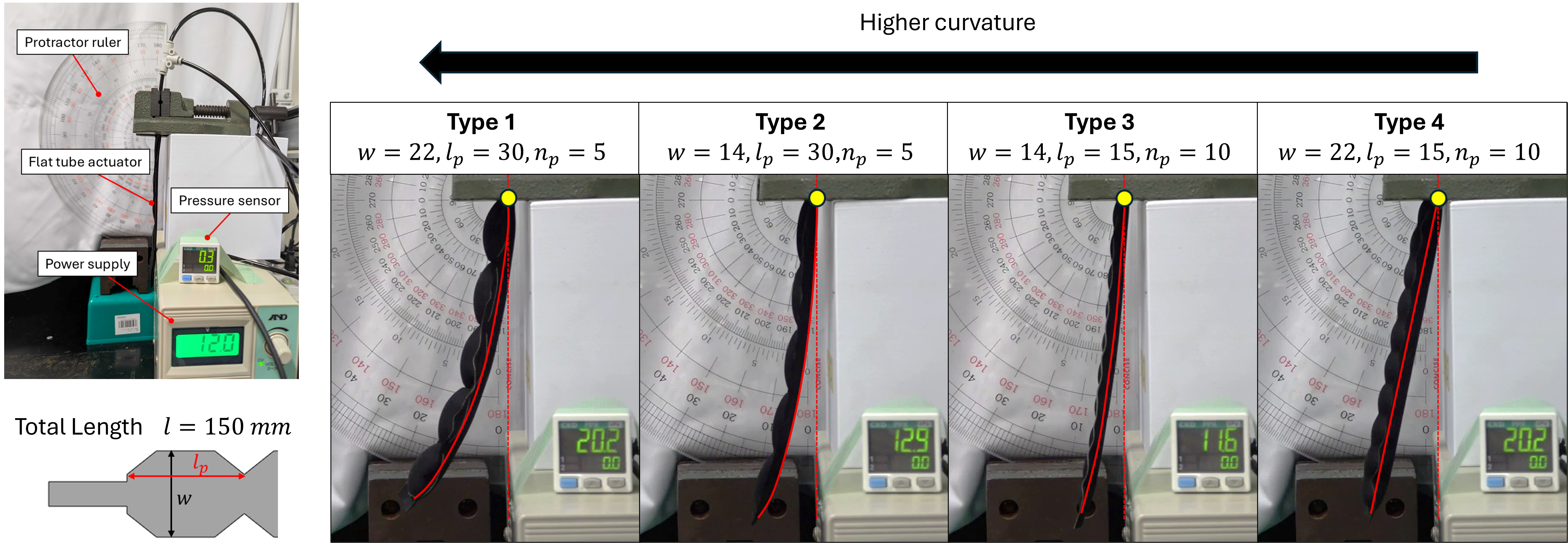}
   \caption{The experiment to study the optimization of the actuator design. (Top Left) The experimental setup. (Bottom Left) Dimension of the actuators with the same total length ($l$) 150 mm, but different width size ($w$), pocket length ($l_p$), and the number of pockets ($n_p$) (Right) Bending behavior for each type of the actuators after actuated, ordering from the highest curvature to the lowest.}
   \label{exp1}
\end{figure*}
   
\section{EXPERIMENTAL EVALUATION}

We investigated the performance of flat tube bending actuators, focusing on bending behavior, air pressure response, and curvature distribution of various actuator designs to understand their effectiveness in shape-changing garments and to determine which configurations offer the most effective deformation for garment integration. The findings from this section establish key parameters for integrating actuators into wearable systems, informing decisions on actuator placement and air supply methods in later sections.

\subsection{Experiment Setup}

An experimental setup was designed to evaluate bending behavior under varying air pressures in different actuator designs. The setup includes:
A pneumatic system with an air compressor (KOBELCO, Model SG4ADIV) connected to an oil mist filter (CKD, Model M3000-W) and an adjustable pressure regulator (TRUSCO, Model TP-3RTOFGB-8). A high-resolution camera and a standard protractor ruler to capture and measure bending angles. A digital pressure sensor (CKD, Model PPX-R01N-6M) with a power supply (AND, Model AD-8724D) to monitor internal air pressure. Four designs of flat tube actuators were used in this experiment. Each actuator has the same length ($l = 150 mm$) with various width size ($w$), pocket length ($l_p$), and the number of pockets ($n_p$), as shown in Fig.\ref{exp1}. The fundamental hexagonal shape and size of the air pockets were chosen based on our previous research \cite{Hayashi}, as it had proven bending capability in the past.

\begin{figure}[thpb]
   \centering
   \begin{subfigure}[b]{0.48\textwidth}
      \includegraphics[width=1\textwidth]{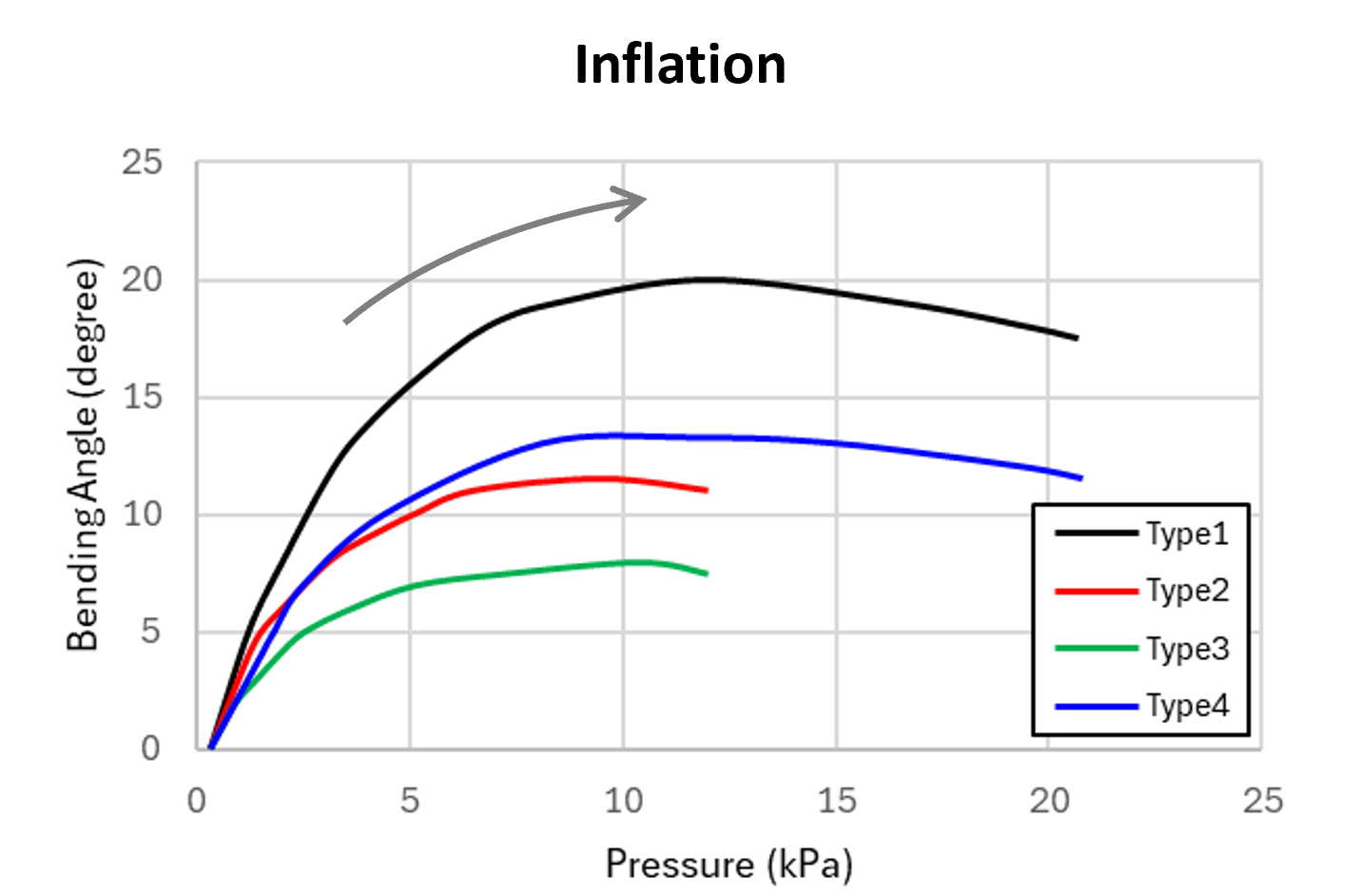}
   \caption{}
   \label{in}
   \end{subfigure}

   \begin{subfigure}[b]{0.48\textwidth}
      \includegraphics[width=1\textwidth]{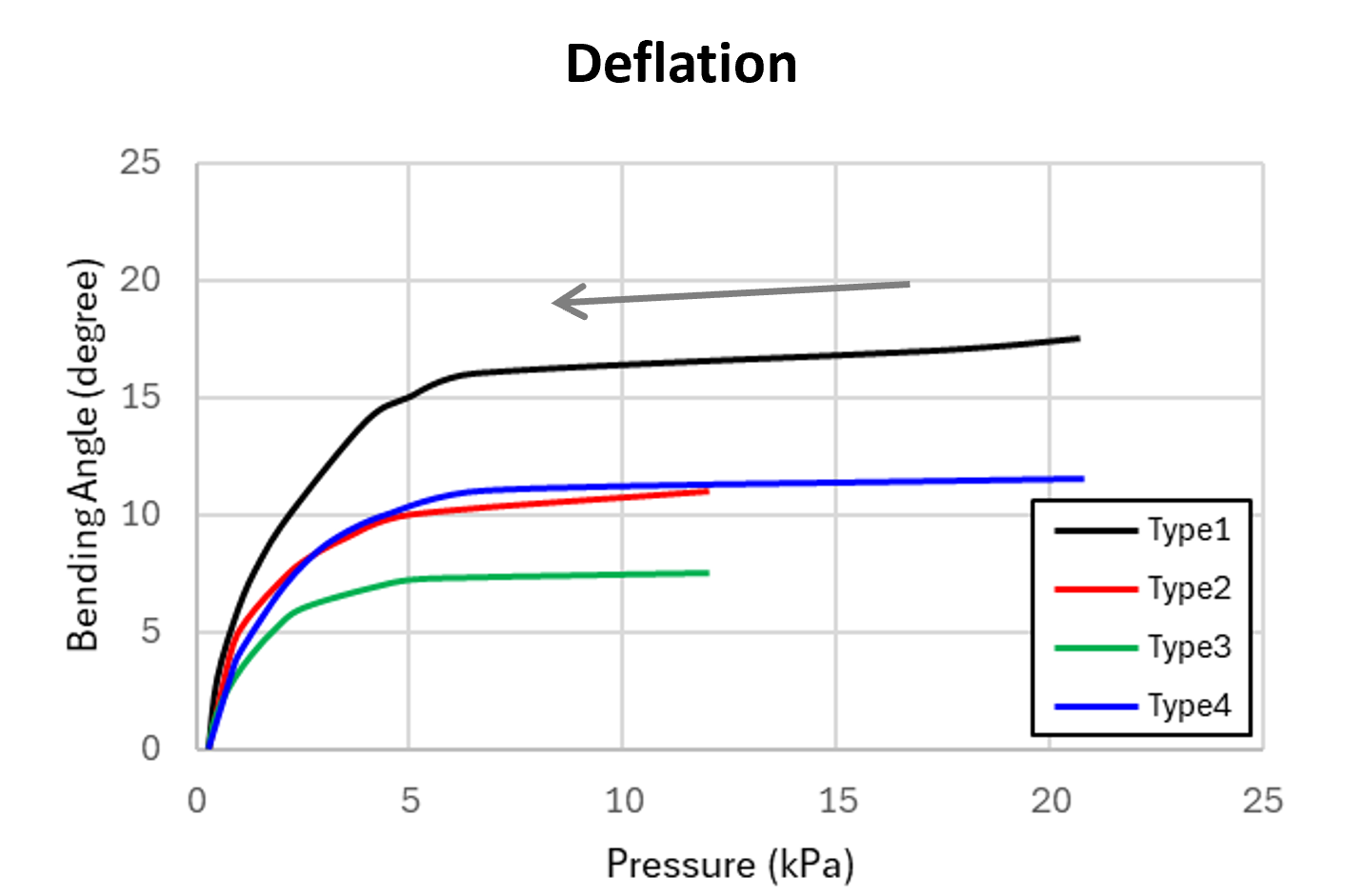}
   \caption{}
   \label{de}
   \end{subfigure}

   \caption{The results of bending angle from supplying different air pressures to the actuators during (a) inflation and (b) deflation. The grey arrow indicates the direction of change in air pressure.}
   \label{inde}
\end{figure}

\subsection{Bending Angle and Pressure Relationship}

A series of tests were conducted by incrementally increasing air pressure from 0 kPa to 20 kPa, then slowly depressurizing the actuators until the pressure reached 0 kPa using the pressure regulator to control the input airflow manually. The bending angles of four actuator types were measured from the start to the end of the actuator length during the inflation and deflation phase, as shown in Fig.\ref{inde}. Type 1 and Type 2 actuators exhibited the highest bending angles under the same pressure conditions as their respective oppositions (Type 4 and Type 3), indicating greater responsiveness. These actuators, which have more prolonged partitions ($l_p = 30$) and fewer air chambers ($n_p = 5$), allow air to fill larger segments quickly, stretch the fabric, gradually shrink the length, leading to rapid and significant bending around their notches.

In contrast, Type 3 and Type 4 actuators exhibited lower bending angles per unit pressure with shorter partitions ($l_p = 15$) and more chambers ($n_p = 10$), as there was less fabric stretch between each partition. Although they initiated bending earlier near the origin, where the fabric stretch occurred the most, their curvature did not increase as significantly across the full actuator length, suggesting a more localized response rather than a uniform shape transformation.

\begin{figure}[thpb]
   \centering
   \includegraphics[width=0.48\textwidth]{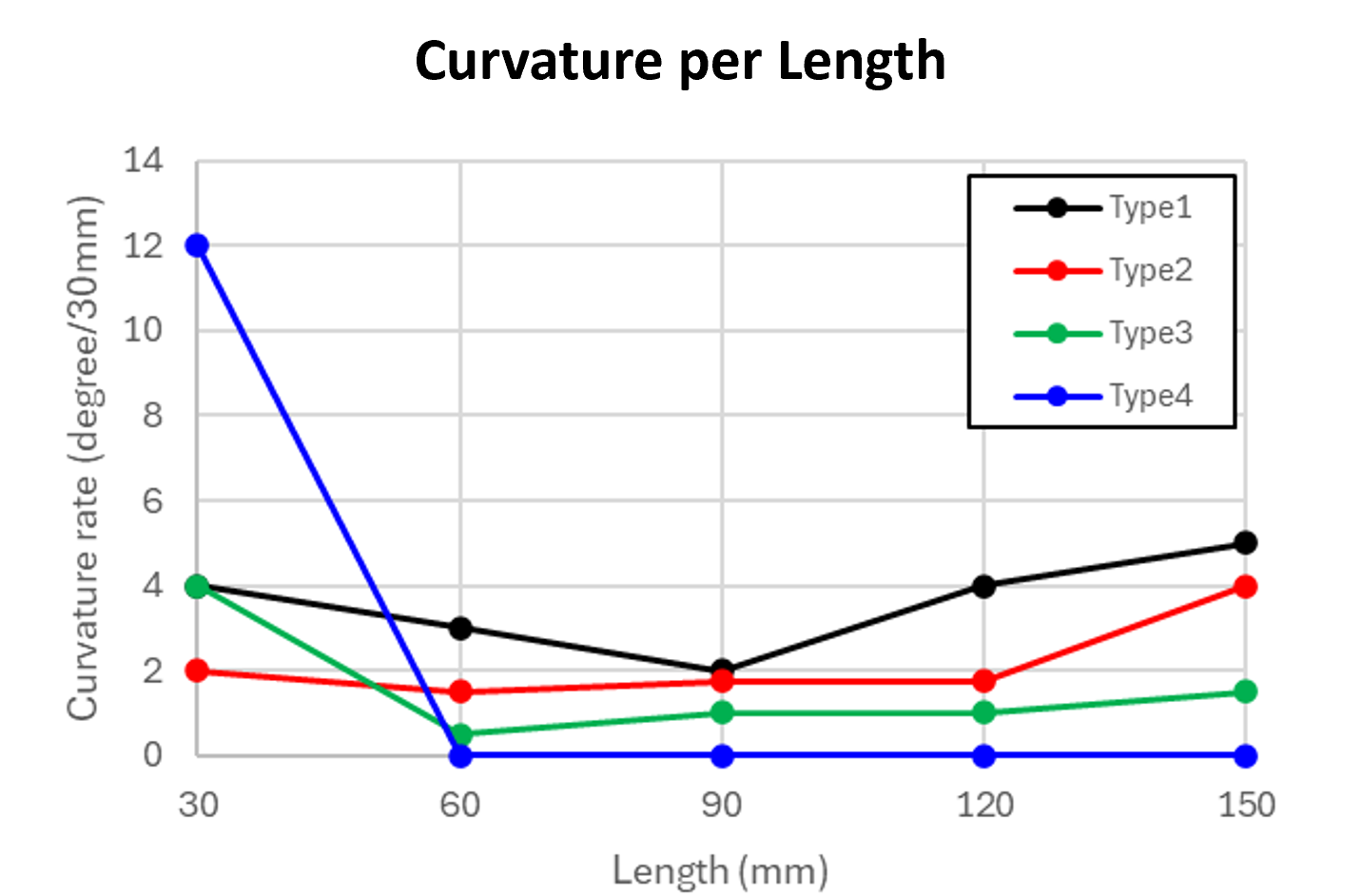}
   \caption{The results of curvature per length by each type of actuator. Type 1 and Type 2 showed great curvature distribution, while Type 3 and Type 4 mostly bend at the beginning along its length.}
   \label{curvepl}
\end{figure}

During the inflation phase (see Fig.\ref{in}), Type 1 and Type 2 responded the fastest, achieving larger bending angles with lower pressures. Type 3 and Type 4 showed an initial quick response near the base but slower overall bending. Meanwhile, in the deflation phase (see Fig.\ref{de}), Type 1 and Type 2 returned to their original state more efficiently, releasing air more uniformly. While Type 3 and Type 4 retained some bending longer, suggesting possible air retention in smaller chambers.

Type 2 and Type 3 actuators kept bending until they reached 9 kPa and started to be overstiffed. They slightly dropped down in angle before becoming steady at 12 kPa. Type 1 and Type 4 actuators appeared to be at their maximum bending angle at around 12 kPa, then overstiffed and stopped moving at 20 kPa. This overstiffening likely occurred because the air pockets had fully expanded. Additional pressure increased internal tension rather than deformation, causing the structure to become rigid.

\subsection{Curvature Distribution}

In addition to the previous experiments, we analyzed curvature-per-length graphs to assess curvature along the actuator length. Results in Fig.\ref{curvepl} indicate that Type 1 and Type 2 achieved more uniform bending, as the bending starts quickly and propagates smoothly, leading to a more immediate shape transformation. Meanwhile, Type 3 and Type 4 show delayed full bending despite initial movement. They primarily bent at the base, with less curvature along the entire length.

These results suggest that Type 1 and Type 2 are preferable for fast actuation and large movement applications requiring full-length bending (e.g., assisting in garment fitting or expansion). Conversely, Type 3 and Type 4 may be useful for gradual, localized adjustments, such as adjusting specific garment sections, but are less effective for large-scale transformations.

\begin{figure}[thpb]
   \centering
   \includegraphics[width=0.48\textwidth]{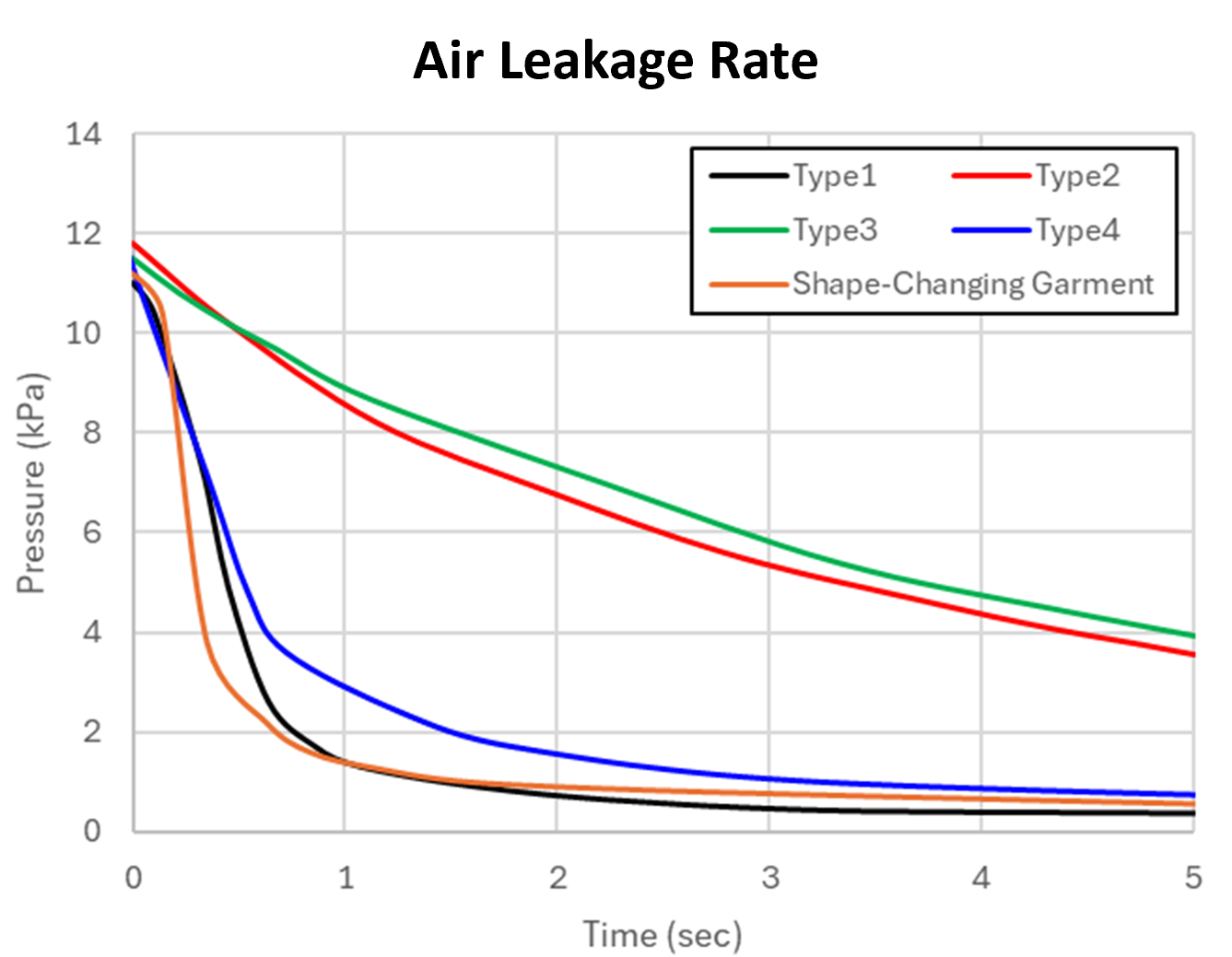}
   \caption{The results of air leakage by each type of actuator. Type 2 and Type 3 have clearly slower leakage compared to other types. The orange line indicates the leakage rate of the shape-changing garment implemented in Section 4. The integrated system showed the highest leakage rate compared to a single actuator of any type.}
   \label{airleak}
\end{figure}

\subsection{Leakage Rate}

Air leakage tests were conducted over time to evaluate pressure retention inside the actuator. In this experiment, we connected the air supply to a shut-off valve (PISCO, Model HV6-6) and a check valve (PISCO, Model CVPU6-6) to prevent air leakage backward to the pneumatic system before joining them to the actuators. The leaking duration was measured from the start of cutting off the air supply from the tubes until the tubes stopped moving. The initial air pressure was 12 kPa for every sample, while the actual measured pressure differed due to different air capacities in each type. The results are shown in Fig.\ref{airleak}. The narrower type ($w = 14$, Type 2 and Type 3) had a visibly slower leakage rate than the broader type ($w = 22$, Type 1 and Type 4). Compared to their respective width size, the actuator with a smaller pocket size ($l_p = 15$, Type 3 and Type 4) tends to have a slower leakage rate than those with a larger pocket size ($l_p = 30$, Type 1 and Type 2), maintaining pressure for a longer duration. Given these results, we could assume that the actuator with a larger volume has a higher leakage rate could be due to the expansion stretch seam openings wider, increasing leakage, while the actuator with more partitions retains air better with less stretch and leakage.

\section{IMPLEMENTATION ON THE SHAPE-CHANGING GARMENT}

\subsection{Optimization of the Flat Tube Actuators}

\begin{figure}[thpb]
    \centering
    \begin{subfigure}[b]{0.24\textwidth}
       \includegraphics[width=1\textwidth]{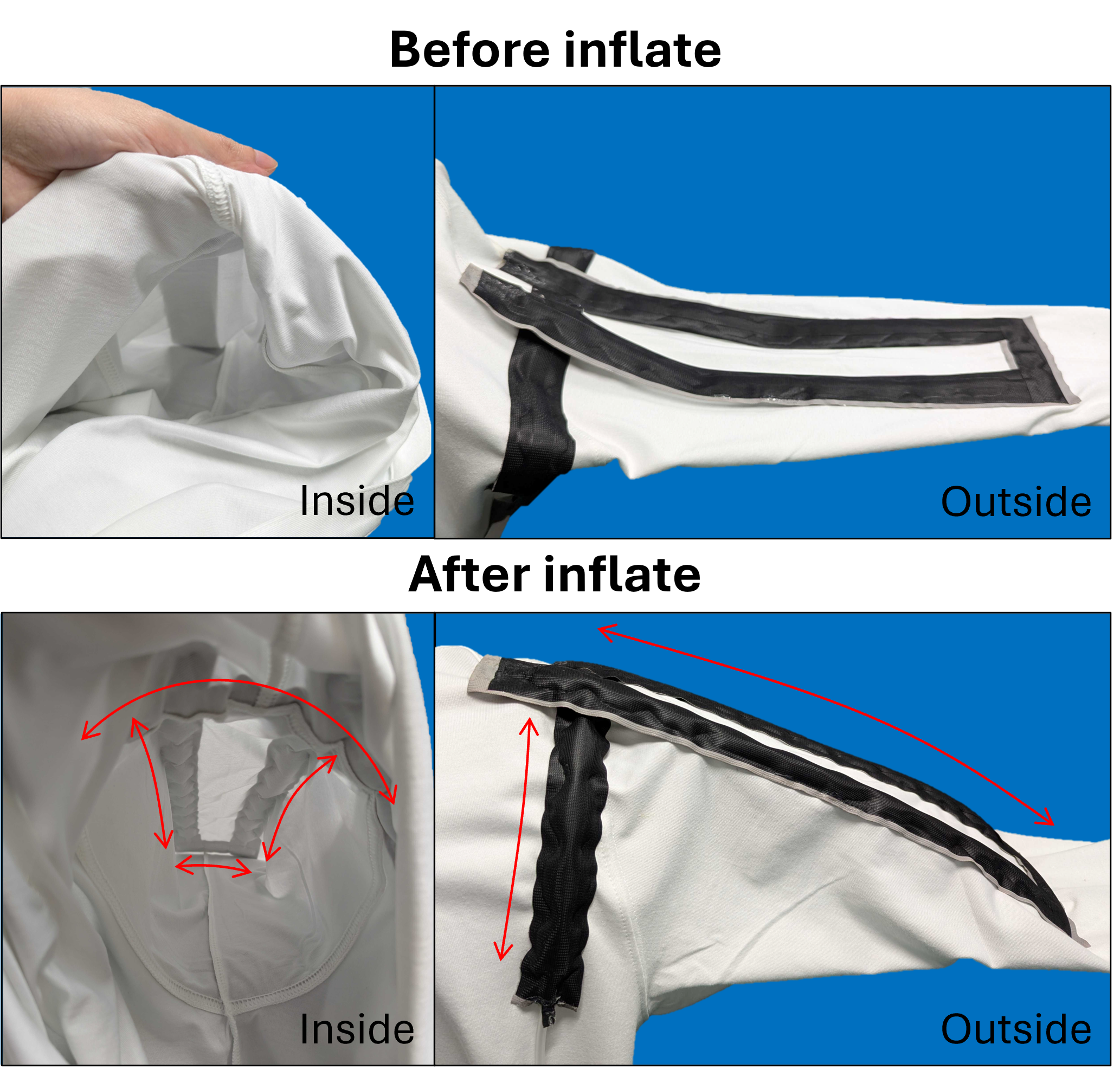}
       \caption{}
       \label{over}
    \end{subfigure}
    \begin{subfigure}[b]{0.22\textwidth}
       \includegraphics[width=1\textwidth]{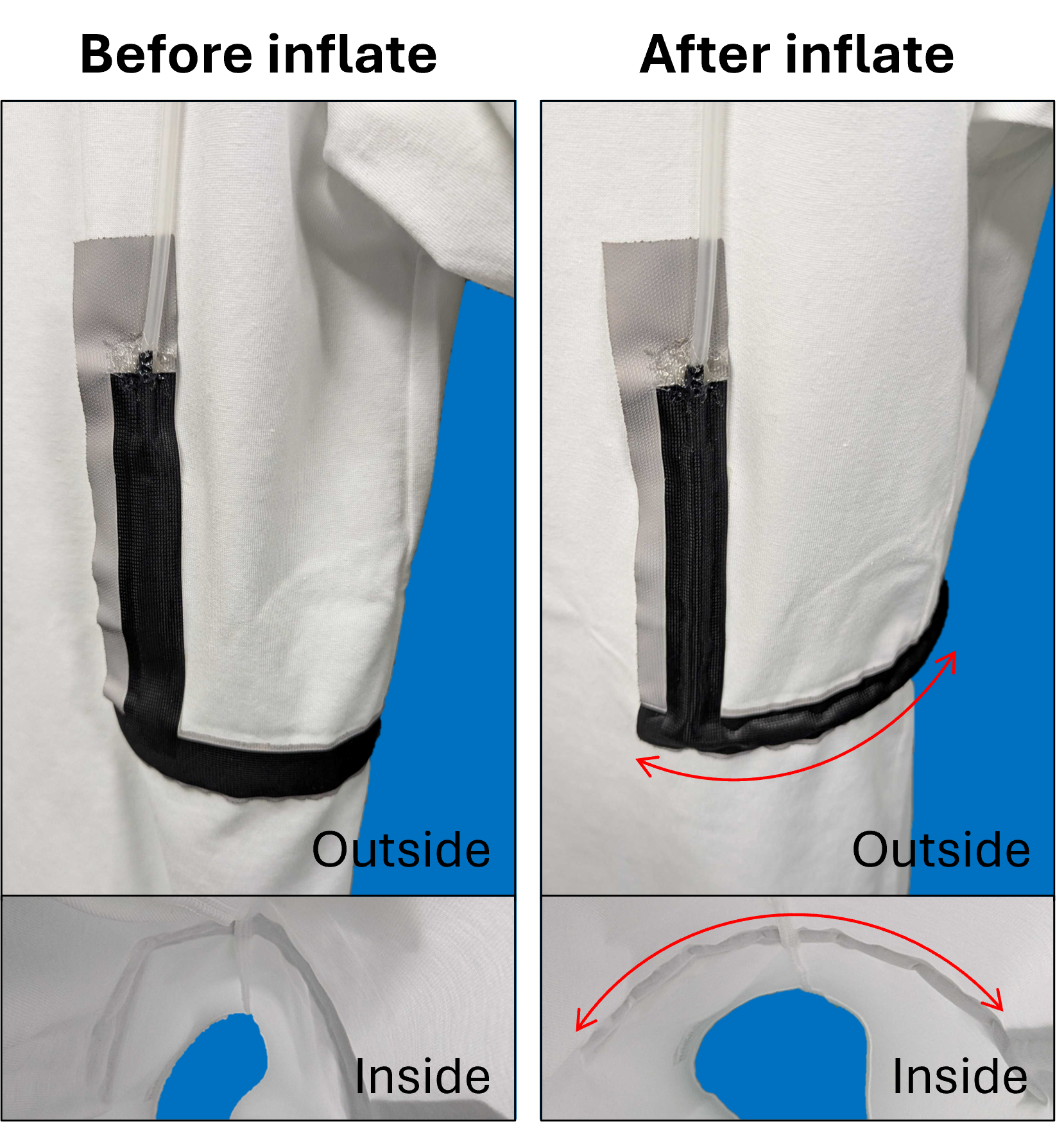}
       \caption{}
       \label{slee}
    \end{subfigure}
    \caption{The results of the optimized shape-changing garment. (a) The inflation of the shoulder and sleeve area. (b) The inflation of the waist.}
    \label{exp2}
    
 \end{figure}

Based on the actuator performance data, we strategically selected and positioned actuator types in the garment to match the functional needs of each zone for assistive dressing. The outfit focused on three key areas: the waist, shoulders, and sleeves. As shown in Fig.\ref{garmax} (Left), actuator placement and flat tube design were chosen according to the results in Section 3. Type 1 and Type 2 actuators were selected due to their superior responsiveness and uniform bending. Type 1 was applied to the area needed to maintain the curvature shape and create openings, while Type 2 was used to expand the wider region. All actuators were connected via polyurethane and silicone tubes to form a single air track to maintain the airflow and pressure consistency. The garment was then connected to an external air supply to be activated. The finished shape-changing garment is shown in Fig.\ref{garmax} (Right).

The garment inflated when supplied with an air source, as shown in Fig.\ref{exp2}. The armhole area around the shoulder widened, forming a circular shape and creating an opening to put an arm in. At the same time, the sleeves also expanded wider and slightly lifted to shape a space in the shoulder area, making it easier to put an arm in or remove. The actuator around the waist area helps expand and shape the body part of the garment, making it easier to fit the user's body shape. After being integrated into the garment, the bending behaviors of both actuator Type 1 and Type 2 acted according to the results achieved from Section 3.

\begin{figure}[thpb]
   \centering
   \includegraphics[width=0.44\textwidth]{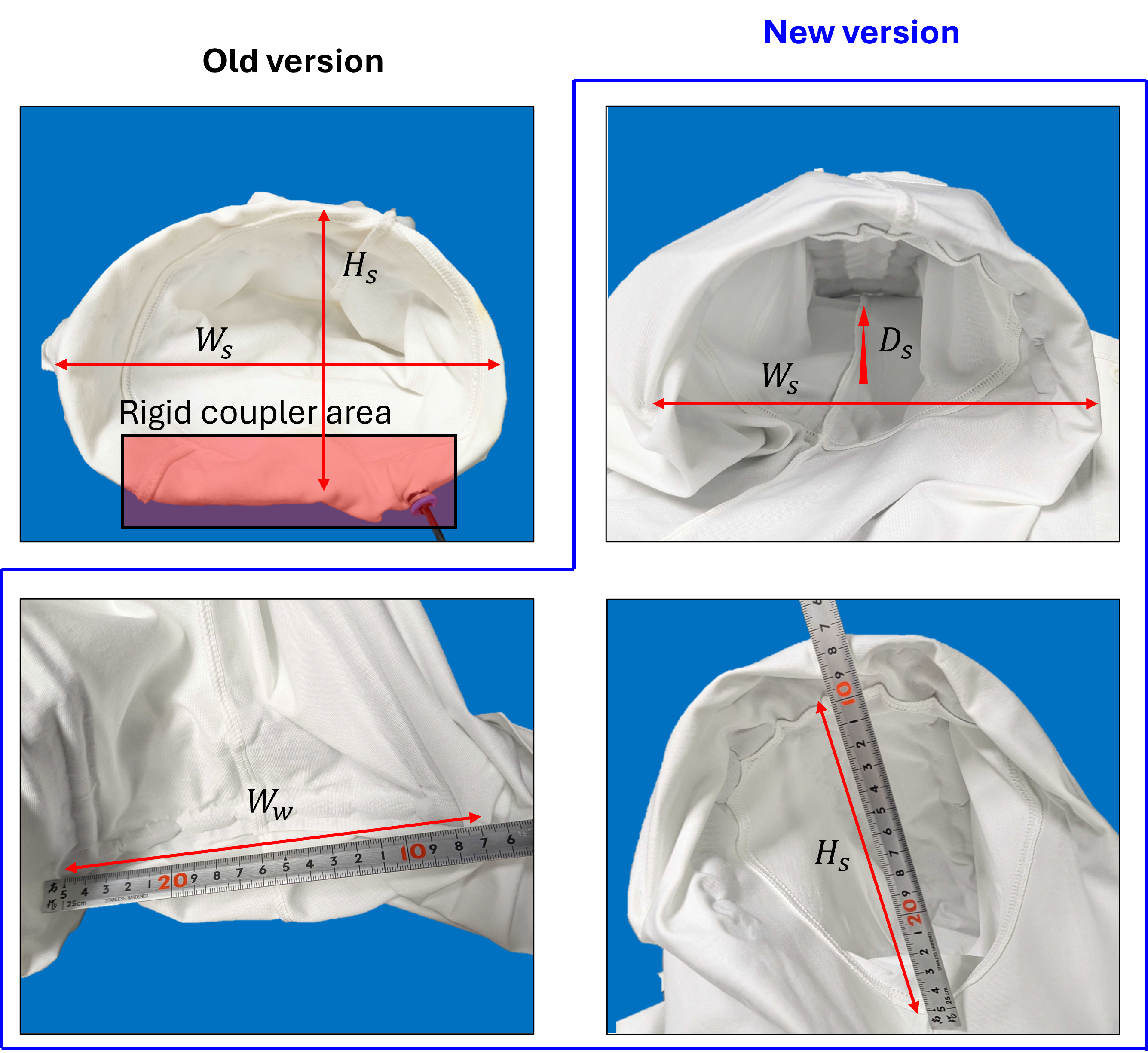}
   \caption{The comparison of the expansion area between our previous version and the new version of the garment. The old version could only shape a flat opening of the sleeve with a limited height $H_s$, while the new version added the depth to the armhole opening $D_s$, with a stretchable height $H_s$, and the addition expanding on the waist area $W_w$.}
   \label{vercomp}
\end{figure}

From our previous research \cite{Hayashi}, the older type of actuator has a rigid coupler area as shown in Fig.\ref{vercomp}, thus limiting the expansion in the sleeve height $H_s$ to around $126.6\pm1.0$ mm, while expanded the width $W_s$ to $201.6\pm1.0$ mm as shown in Table 1. In contrast to the new version, which expands the sleeve width $W_s$ to approximately the same size of $202.0\pm4.2$ mm, it also extends the sleeve outward to form a structure with an inner depth $D_s$ about $234.4\pm7.3$ mm. Meanwhile, the height of the sleeve $H_s$ could still be stretched downward to $160.5\pm5.6$ mm without the rigid structure of the coupler. Additionally, an expansion $W_w$ of around $192.4\pm2.9$ mm was also created on the waist area.

\subsection{Air Supply and Leakage Rate}

The operating pressure of the garment was tested based on its ability to maintain its shape. While the garment can be fully inflated at 20 kPa, a minimum operating pressure of 12 kPa was necessary to maintain functional shape transformation. Additionally, as the Type 1 actuator will gradually bend less from being overstiffed at the higher pressure, the most desirable shape should be as close to 12 kPa as possible. Compared to the older version, which operated at 40 kPa, this version used less than half of the air pressure due to a smaller amount of air required, and the single route airflow prioritized the parts that needed higher stiffness to maintain the shape.

\begin{table}[thpb]
   \caption{THE EXPANSION SIZE ON EACH AREA}
   \label{expz}
   \begin{center}
   \begin{tabular}{|c|c|c|c|c|}
   \hline
   (mm) & $W_s$ & $H_s$ & $D_s$ & $W_w$\\
   \hline
   Old & $201.6\pm1.0$ & $126.6\pm1.0$ & - & - \\
   \hline
   New & $202.0\pm4.2$ & $160.5\pm5.6$ & $234.4\pm7.3$ & $192.4\pm2.9$ \\
   \hline
   \end{tabular}
   \end{center}
\end{table}

To make clothes suitable for everyday use, we studied the optional air-supplying methods to be used with the garment in compact form. Three methods were used in this experiment: an electric air pump (LANTRO JS, Model BnhPJ50r), a foot pump (CAPTAIN STAG, Model UX-0904), and a hand pump (ARAM, Model 4104-11).

\begin{table}[h]
   \caption{THE MAXIMUM PRESSURE BY DIFFERENT SUPPLYING METHOD}
   \label{supp}
   \begin{center}
   \begin{tabular}{|c|c|c|}
   \hline
    Supplying Method & Maximum Pressure (kPa) & Input\\
   \hline
   Electric Air Pump & 10.4 & $24 V_{dc}$\\
   \hline
   Foot Pump & 6.0 & $\sim 300 N$ \\
   \hline
   Hand Pump & 3.6 & $\sim 150 N$ \\
   \hline
   \end{tabular}
   \end{center}
\end{table}

Table 2 shows the maximum pressure generated by the different air-supplying methods we used in this research. The small electrical air pump provided the most consistent airflow to the garment, while the other two methods struggled to maintain the air pressure due to the internal air leakage of the garment, causing consistent pressure drops from inadequate airflow.

As shown in Fig.\ref{airleak}, the garment-integrated actuators exhibited the fastest pressure drop, likely due to fabric permeability along all actuator lengths. Though the curve of the leakage seemed to be most similar to that of the Type 1 actuator, the leakage rate was much faster, whilst portions of the air were maintained in the garment longer because the actuator connections were much longer.

\subsection{Discussion}

Integrating flat tube actuators into shape-changing garments presents a promising approach for adaptive and assistive wearables. The experimental results demonstrate that Type 1 and Type 2 actuators are the most suitable for garment applications due to their high responsiveness and uniform bending, making them ideal for facilitating garment expansion and contraction. These actuators provided more effective shape transformation across the garment, ensuring smooth and controlled adjustments. In contrast, Type 3 and Type 4 actuators, which exhibited greater bending near the base, proved to be more useful for localized shape modifications, such as tightening specific clothing sections or providing structural support in targeted areas.

Another key consideration is the placement of actuators within the garment. Our findings showed that actuators positioned at the waist effectively adjusted garment tightness, improving both comfort and adaptability. Those integrated into the armholes assisted individuals with limited mobility by expanding openings for more effortless dressing while maintaining fabric flexibility. Additionally, actuators along the sleeves created a structured space to ease arm insertion, ensuring a smoother dressing process for users with reduced dexterity.

Air leakage remains a critical challenge in maintaining consistent shape transformation. Our tests revealed that garment-integrated actuators exhibited a faster pressure drop than standalone actuators, primarily due to fabric permeability and sealing limitations. We determined that a minimum operating pressure of 12 kPa was necessary to maintain reliable actuation. Optimizing air supply methods is essential for practical application. Our results showed that while electric air pumps provided the most efficient inflation, they lacked only a small amount of additional pressure to maintain full operation at the optimized level. Manual methods offered portability and user control but lacked sufficient airflow to offset leakage. Achieving the right balance between air retention, sealing quality, and air capacity will be key to enabling reliable daily use. These limitations may be addressed through improved sealing techniques, low-permeability fabrics, and compact, high-efficiency pumps designed for wearables. Meanwhile, moderate air leakage may also help reduce friction during dressing, enabling smoother garment transitions \cite{Hayashi}.

While this study focused on the actuator’s performance and garment integration, several key areas remain for future investigation. These include evaluating user compatibility through long-term wearability and comfort studies, and improving durability by conducting strain and fatigue tests under repeated use. Additionally, assessing the thermal performance of the system during extended operation is essential to ensure safety and comfort. Further optimization of fabrication cost and material selection will also be explored to enhance feasibility for consumer-level wearable applications.

\section{CONCLUSIONS}

This study presented the design and evaluation of flat tube actuators integrated into shape-changing garments for assistive dressing. Experimental results showed that Type 1 and Type 2 actuators offer superior bending performance, making them ideal for wearable applications. Their integration demonstrated the potential to enhance accessibility by enabling self-adjusting clothing for individuals with limited mobility. Air leakage and supply limitations remain key challenges, but our findings suggest that practical solutions are achievable. Future research will address user comfort, actuator durability, thermal effects, and cost reduction to advance real-world usability.

\addtolength{\textheight}{-12cm}   




\section*{ACKNOWLEDGMENT}

This study was partially supported by JST [Moonshot R\&D][Grant Number JPMJMS2034] and MEXT/JSPS KAKENHI Grant Number JP23H04343.


\end{document}